\documentclass[letterpaper]{article} 
\usepackage[]{aaai2027}  
\usepackage[hyphens]{url}  
\usepackage{graphicx} 
\usepackage{natbib}  
\usepackage{caption} 
\usepackage{algorithm}
\usepackage{algorithmic}
\usepackage{amsmath, amsfonts}

\usepackage{newfloat}
\usepackage{listings}
\DeclareCaptionStyle{ruled}{labelfont=normalfont,labelsep=colon,strut=off} 
\floatstyle{ruled}
\newfloat{listing}{tb}{lst}{}
\floatname{listing}{Listing}

\usepackage{booktabs}

\title{LightningHead: Audio-Driven DiT with Motion-Appearance Warping for Real-Time One-Shot Portrait Animation}

\title{LightningHead: Audio-Driven DiT with Motion-Appearance Warping for Real-Time One-Shot Portrait Animation}
\author {
    Yudi Ruan\textsuperscript{\rm 1,\rm 2,\rm 3,\rm 6},
    Eric Sheen\textsuperscript{\rm 3,\rm 4},
    Huaiqu Feng\textsuperscript{\rm 5}\corresponding,
    Weikai Li\textsuperscript{\rm 2,\rm 6}\corresponding
}
\affiliations {
    \textsuperscript{\rm 1}College of Engineering, Carnegie Mellon University\\
    \textsuperscript{\rm 2}School of Computer Science and Artificial Intelligence, Shandong Jianzhu University\\
    \textsuperscript{\rm 3}North Model Labs\\
    \textsuperscript{\rm 4}David R. Cheriton School of Computer Science, University of Waterloo\\
    \textsuperscript{\rm 5}College of Control Science and Engineering, Zhejiang University\\
    \textsuperscript{\rm 6}Key Laboratory of Complex Systems Optimization and Intelligent Control of Chongqing Municipal Education Commission\\
    alaosion@zju.edu.cn, leeweikai@sdjzu.edu.cn
}

\begin{document}

\maketitle

\begin{abstract}
Diffusion-based models have demonstrated strong generative capacity for portrait animation, yet their substantial computational overhead hinders deployment in real-time, interactive avatar systems. We introduce LightningHead, a lightweight, audio-driven portrait animation framework that supports real-time, one-shot, and arbitrarily long talking-head generation on consumer-grade GPUs. Given a single reference image, LightningHead enables full-duplex interaction, yielding expressive facial dynamics during speech and natural, responsive behaviors during listening. We first train a motion–appearance warping model that separates avatar videos into appearance features and motion latents. A KL-regularized motion encoder extracts motion latents on a smooth, motion-structured manifold suitable for diffusion-based motion synthesis. An audio-conditioned Diffusion Transformer (DiT) is subsequently trained to generate temporally coherent motion latents within this manifold. To retain rich audio semantics in a streaming setting, we propose Contextual Audio Queuing (CAQ), a mechanism that encodes long-range audio context while computing features only for the current temporal window. In addition, we introduce a latent contrastive synchronization loss to improve audio–lip alignment directly in the motion latent space. To facilitate comprehensive evaluation, we construct LightningBench, a benchmark comprising carefully curated in-the-wild videos. Extensive experiments show that LightningHead attains state-of-the-art performance, while achieving 27.4 FPS on a single NVIDIA L4 GPU.
\end{abstract}


\section{Introduction}
One-shot audio-driven portrait animation has become a critical building block for interactive digital humans, with applications spanning real-time video conferencing, online education, virtual customer service, and entertainment. Unlike offline video synthesis, practical deployment of these systems demands a stringent combination of low end-to-end latency, stable long-term identity preservation, precise lip--phoneme synchronization, and natural head motion, all while operating within the memory and compute budgets of consumer-grade GPUs, so that such systems can be deployed at scale with acceptable serving cost.

Existing paradigms struggle to satisfy these requirements simultaneously.
Early GAN- and 3DMM-based methods~\cite{prajwal2020lip,zhang2023sadtalker}
are efficient but bounded by predefined motion spaces and limited
expressiveness, while modern pixel-level diffusion
models~\cite{tian2024emo,xu2024hallo} deliver impressive fidelity at a cost
far from real-time, as every frame requires iterative denoising of
high-dimensional visual latents. NeRF- and 3D Gaussian Splatting-based
renderers~\cite{guo2021ad,li2023efficient,cho2024gaussiantalker} are fast and
photorealistic but demand per-subject optimization and generalize poorly to
unseen identities. A promising middle ground is to generate a compact motion
representation with a lightweight generative model and render it via warping;
however, existing motion-latent methods leave key obstacles to streaming
deployment unresolved, including unstable audio features under small-chunk
generation and weak lip-sync supervision in the latent space.

\begin{figure}[t]
\centering
\includegraphics[width=0.95\columnwidth]{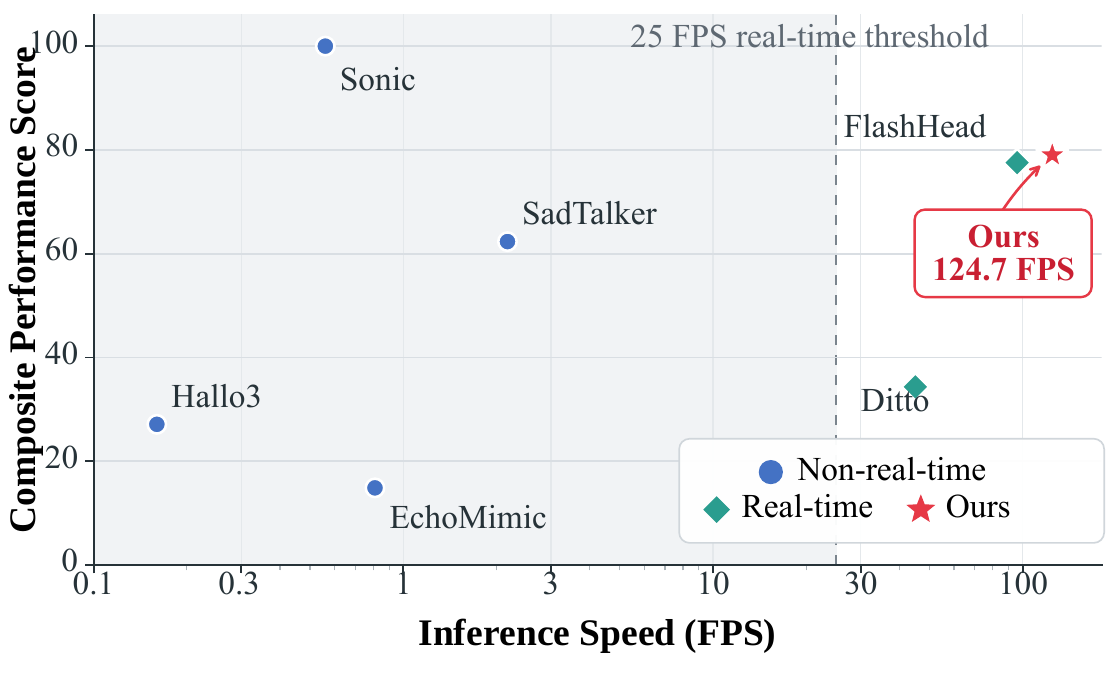}
\caption{Speed--quality trade-off on HDTF. The composite performance score is the equal-weight mean of min-max normalized FID$\downarrow$, FVD$\downarrow$, Sync-C$\uparrow$, and Sync-D$\downarrow$; inference speed is measured on an NVIDIA RTX 4090.}
\label{fig:teaser}
\end{figure}

To balance visual fidelity and generation speed, we propose LightningHead, a
one-shot portrait animation framework that couples a motion--appearance warping
model with a lightweight audio-driven motion generation transformer: following
the warping paradigm of LivePortrait~\cite{liveportrait}, a reconstruction-based
warping model disentangles portrait videos into appearance features and compact
motion latents that decode into implicit keypoints, and an audio-conditioned
Diffusion Transformer (DiT)~\cite{dit} predicts only these low-dimensional
motion latents rather than high-dimensional visual latents. Our main contributions are:
\begin{itemize}
\item We retrain the full motion–appearance warping model with a KL-regularized motion encoder, replacing the original appearance-structured features with motion-structured latent representations. These latents lie on a smooth, low-dimensional manifold better suited as the target space for motion DiT-based generation and can be decoded by lightweight heads into implicit keypoints that act as learned blendshapes.
\item We introduce a lightweight audio-conditioned DiT architecture for streaming motion generation, equipped with Contextual Audio Queuing (CAQ) to stabilize audio representations across short sequential segments and a latent contrastive synchronization loss to enforce lip synchronization directly in the motion latent space.
\item We provide a curated in-the-wild evaluation benchmark, LightningBench. Experiments on HDTF and LightningBench demonstrate competitive visual quality and state-of-the-art lip synchronization, with the optimized pipeline achieving 27.4~FPS on an NVIDIA L4 GPU and 124.7~FPS on an NVIDIA RTX 4090, thereby satisfying real-time performance requirements (Fig.~\ref{fig:teaser}).
\end{itemize}
\section{Related Work}
\subsection{Audio-Driven Video Generation}
\textbf{Pixel-level diffusion generation.} One line of work synthesizes full-frame visual latents directly from audio. Early GAN-based methods such as Wav2Lip~\cite{prajwal2020lip} inpaint the mouth region under a pretrained lip-sync expert, and MuseTalk~\cite{musetalk} accelerates this recipe via latent-space inpainting. With the rise of diffusion models~\cite{ho2020denoising}, DiffTalk~\cite{shen2023difftalk} and EMO~\cite{tian2024emo} condition full-frame denoising directly on speech, Hallo~\cite{xu2024hallo} and Hallo2~\cite{cui2025hallo2} extend the paradigm to long-duration and high-resolution synthesis, and EchoMimic~\cite{chen2025echomimic} and V-Express~\cite{wang2024v} introduce finer conditioning control. These models achieve impressive fidelity, but every frame requires iterative denoising of high-dimensional visual latents through a heavy U-Net or DiT backbone. 

\textbf{Motion latent generation.} An alternative line decouples audio-to-motion prediction from rendering: a generative model predicts a compact motion representation, which a separate renderer converts to pixels. Early instantiations rely on explicit parametric spaces, with SadTalker~\cite{zhang2023sadtalker} and VividTalk~\cite{sun2025vividtalk} regressing 3DMM coefficients from speech, and are therefore constrained by predefined low-dimensional bases. Recent methods instead generate learned implicit motion latents: AniTalker~\cite{anitalker} diffuses an identity-decoupled motion code, FLOAT~\cite{float} performs flow matching in a motion latent space, and Ditto~\cite{li2025ditto} applies motion-space diffusion for controllable real-time synthesis. Since the motion latent is orders of magnitude lower-dimensional than visual latents, the generative component becomes cheap enough for real-time use. LightningHead follows this paradigm but addresses two issues that these methods leave unresolved in streaming small-chunk generation: CAQ stabilizes audio features across chunk boundaries, and a latent contrastive sync loss supervises lip synchronization directly in the motion latent space rather than in pixel space.

\subsection{Motion-Appearance Disentanglement}
Disentangling motion from appearance is a long-standing goal in face animation and underpins the renderer of most motion-latent methods. First Order Motion Model~\cite{fomm} pioneered self-supervised disentanglement by learning sparse 2D keypoints with local affine transformations that drive a dense warping field, and follow-up work enriched the motion basis with thin-plate-spline transformations~\cite{tpsmm}. Face vid2vid~\cite{facevid2vid} lifted this paradigm to 3D, learning unsupervised implicit 3D keypoints that factorize facial dynamics into canonical keypoints, head pose, and expression deformations, thereby enabling one-shot free-view synthesis. Building directly on this implicit-keypoint formulation, LivePortrait~\cite{liveportrait} scales training to large mixed image--video corpora, upgrades the motion extractor to a ConvNeXt~\cite{convnext} backbone, and introduces stitching and retargeting modules for region-aware control; the resulting warping renderer offers a markedly better fidelity--speed trade-off than per-frame generative decoding.

Nevertheless, these frameworks are designed for video-driven reenactment: motion is extracted frame by frame from a driving video. Moreover, we empirically observe that the features produced by LivePortrait's ConvNeXt extractor are appearance structured and heavy-tailed, adequate for retargeting but ill-suited as a target distribution for training a diffusion model. We therefore retrain the entire disentanglement model with a KL-regularized motion encoder in the spirit of variational autoencoders~\cite{vae}, obtaining a smooth, motion-structured latent space. Our audio-conditioned DiT predicts the underlying motion latents directly from speech, enabling one-shot animation from a single image without any driving video.

\begin{figure*}[t]
\centering
\includegraphics[width=0.95\textwidth]{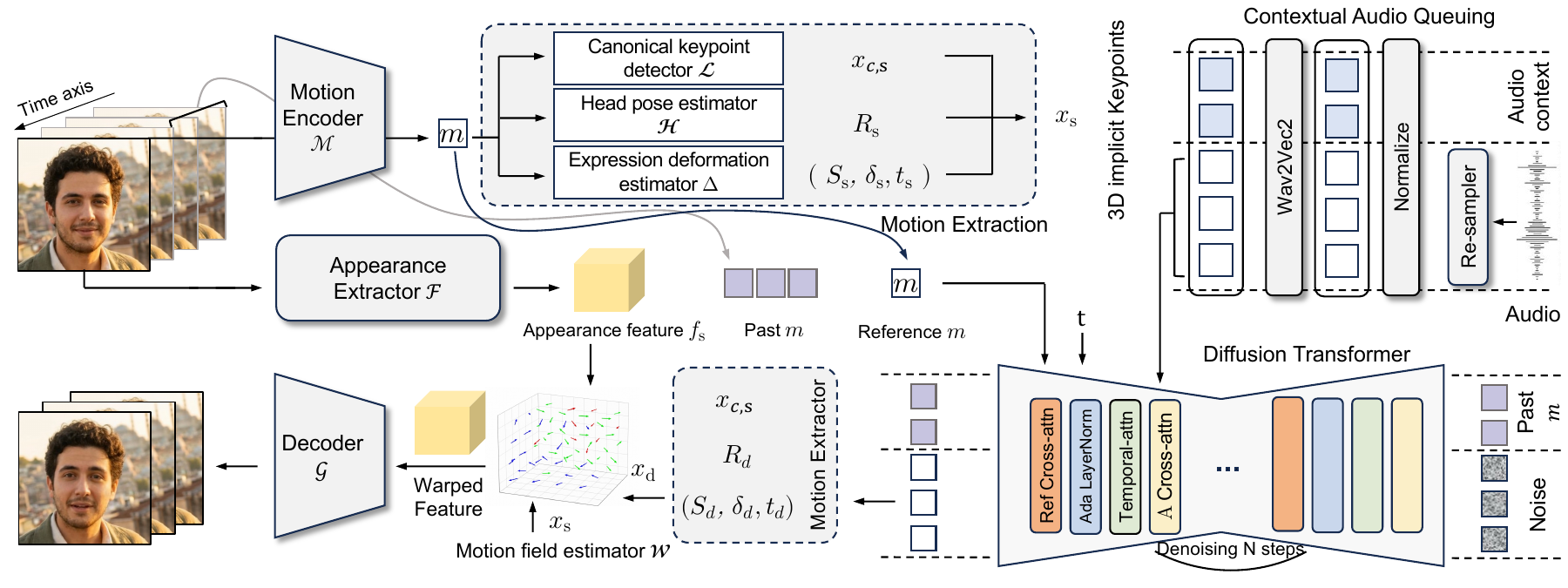}
\caption{Architecture overview of LightningHead. Audio features are extracted by Wav2Vec2 and fed into a DiT to predict motion latents, and the warping model renders the final frames from the appearance features and driving keypoints.}
\label{fig:arch}
\end{figure*}

\section{Proposed Method}
\subsection{Problem Formulation}
Given a single reference portrait $I_0$ and an audio stream $A$, the goal is to synthesize frames $\{\hat{I}_t\}$ whose lip motion is synchronized with $A$ while identity and background remain faithful to $I_0$. We factorize generation into motion prediction and appearance warping. Motion is generated chunk by chunk: a DiT jointly denoises a chunk of $N$ consecutive motion latents $M = (m_1, \dots, m_N) \in \mathbb{R}^{N \times d}$ conditioned on the audio stream, and each frame is then rendered as
\begin{equation}
\label{eq:warp}
\hat{I}_t = \mathcal{R}(I_0, m_t),
\end{equation}
where $m_t \in \mathbb{R}^{d}$ denotes the motion latent of frame $t$ within the current chunk and $\mathcal{R}$ is the rendering path of the warping model, which first decodes $m_t$ into facial parameters through lightweight heads and then warps the appearance features of $I_0$ accordingly. The DiT thus operates entirely on the compact motion latents rather than on any pixel-level representation.

\subsection{KL-Regularized Motion Representation}
\label{subsec:motion}

Our motion representation follows the implicit-keypoint warping formulation pioneered by face vid2vid~\cite{facevid2vid} and refined by LivePortrait~\cite{liveportrait}. The framework comprises an appearance feature extractor $\mathcal{F}$, a motion encoder $\mathcal{M}$, a canonical keypoint detector $\mathcal{L}$, a head pose estimator $\mathcal{H}$, an expression deformation estimator $\Delta$, a warping field estimator $\mathcal{W}$, and a generator $\mathcal{G}$. $\mathcal{F}$ maps the reference image $I_0$ to a 3D appearance feature volume $f_s$. On the motion side, as shown in Fig.~\ref{fig:arch}, $\mathcal{M}$ first compresses an input frame $I$ into a compact motion latent $m$, from which three lightweight heads decode explicit motion parameters: $\mathcal{L}$ predicts the canonical keypoints $x_{c} \in \mathbb{R}^{K \times 3}$, $\mathcal{H}$ predicts the head pose $R \in \mathbb{R}^{3 \times 3}$, and $\Delta$ predicts the scale $s \in \mathbb{R}$, the expression deformation $\delta \in \mathbb{R}^{K \times 3}$, and the translation $t \in \mathbb{R}^{3}$.

The source and driving 3D implicit keypoints are then composed from the decoded parameters as
\begin{align}
x_s &= s_s \cdot \bigl(x_{c,s} R_s + \delta_s\bigr) + t_s, \label{eq:xs} \\
x_d &= s_d \cdot \bigl(x_{c,s} R_d + \delta_d\bigr) + t_d, \label{eq:xd}
\end{align}
where subscripts $s$ and $d$ denote parameters decoded from the source and driving motion latents, respectively. Both compositions share the source canonical keypoints $x_{c,s}$, so identity-specific facial geometry is preserved while pose and expression are taken from the driving side.

\begin{figure}[t]
\centering
\includegraphics[width=0.95\columnwidth]{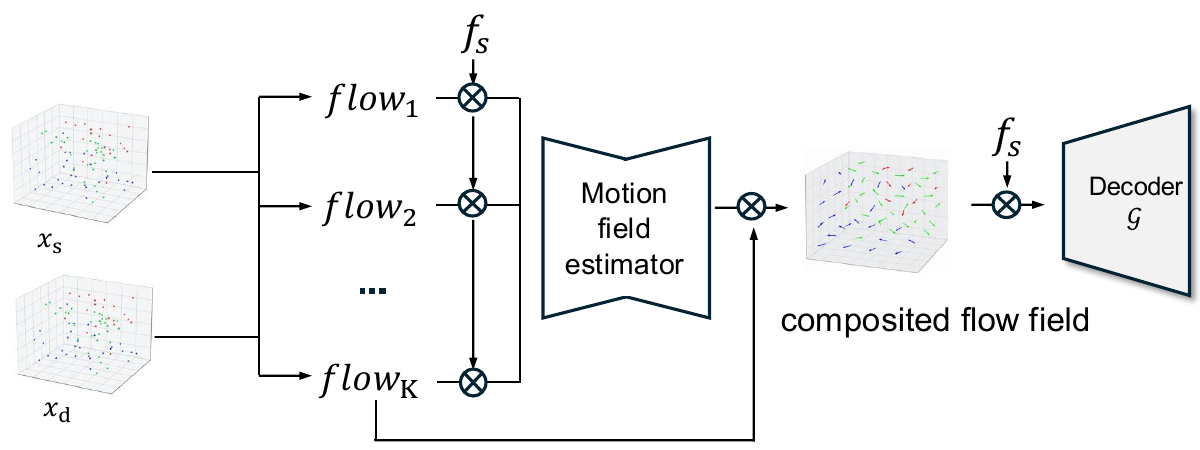}
\caption{Warped feature generation. Each of the $K$ implicit keypoint pairs from $(x_s, x_d)$ induces a candidate flow that warps the appearance feature volume $f_s$; the flow-warped features are concatenated and fed to the motion field estimator $\mathcal{W}$, which estimates the composited flow field used to warp $f_s$ before decoding by $\mathcal{G}$.}
\label{fig:warping}
\end{figure}

The warped feature is then generated following face vid2vid~\cite{facevid2vid}, as illustrated in Fig.~\ref{fig:warping}. From the $K$ implicit keypoint pairs $\{(x_{s,k}, x_{d,k})\}_{k=1}^{K}$, we construct $K$ candidate flows, each induced by a first-order approximation around the corresponding keypoint pair. Each candidate flow warps the appearance feature volume $f_s$, and the $K$ flow-warped features are concatenated and fed to the motion field estimator $\mathcal{W}$, which estimates the final composited flow field. The composited field warps $f_s$, and the warped feature is finally passed to the generator $\mathcal{G}$ to synthesize the output image:
\begin{equation}
\hat{I} = \mathcal{G}\bigl(\mathcal{W}(f_s, x_s, x_d)\bigr).
\end{equation}

These formulae summarize the core motion--appearance disentanglement: appearance is encoded once from $I_0$, while motion is compactly captured by the keypoint parameterization.

However, we empirically find that the motion latents produced by the original LivePortrait ConvNeXt backbone are appearance structured and heavy-tailed (Fig.~\ref{fig:latent}), and are thus ill-suited as a diffusion target. To address this issue, we retrain the entire warping model end to end with a variational objective~\cite{vae}. To this end, $\mathcal{M}$ is equipped with a lightweight variational output head that predicts the mean $\mu(I)$ and variance $\sigma^2(I)$ of a diagonal Gaussian posterior $q(m \mid I) = \mathcal{N}\bigl(\mu(I), \mathrm{diag}\,\sigma^2(I)\bigr)$; during training, the motion latent is sampled via the reparameterization trick, $m = \mu(I) + \sigma(I) \odot \epsilon$ with $\epsilon \sim \mathcal{N}(0,\mathbf{I})$, while at inference we take the posterior mean. The training objective is then augmented with a KL-divergence regularizer.

Concretely, we adopt the full training objective of face vid2vid~\cite{facevid2vid} and LivePortrait~\cite{liveportrait}, which comprises implicit-keypoint equivariance and prior losses, head pose and deformation priors, cascaded perceptual and GAN losses, and a face-id loss~\cite{arcface}; we denote it collectively as $\mathcal{L}_{\mathrm{base}}$ and augment it with our KL regularizer:
\begin{equation}
\label{eq:warploss}
\mathcal{L}_{\mathrm{warp}} = \mathcal{L}_{\mathrm{base}} + \lambda_{\mathrm{kl}} \, \mathrm{KL}\bigl(q(m \mid I) \,\|\, \mathcal{N}(0,\mathbf{I})\bigr).
\end{equation}
This single-stage training shapes the motion latents into a smooth, approximately Gaussian space, while the warping decoder simultaneously learns to render from exactly this space, making the latents directly suitable as a diffusion target. Once trained, all components of the warping model are frozen; the generative DiT is subsequently trained in this fixed motion latent space. At inference, the motion latents predicted by the DiT are decoded by the frozen heads into facial parameters and composed via Eq.~\eqref{eq:xd} to drive the warper.

\subsection{Contextual Audio Queuing}
\label{subsec:caq}
In streaming generation, audio arrives in short chunks, yet a chunk alone carries too little semantic information, so chunk-confined encoding yields unstable features that fluctuate across chunk boundaries and translate into jittery lip motion. Contextual Audio Queuing (CAQ), inspired by the temporal audio context cache of FlashHead~\cite{flashhead}, therefore enlarges the encoding context while restricting the driving condition to the current chunk.

Instead of buffering raw audio, CAQ maintains one fixed-length feature queue per encoder layer: for each of the $L$ layers of the frozen Wav2Vec2~\cite{wav2vec2} backbone, a queue $C^{(\ell)}$ of $S$ tokens spanning $T_{\max}$ seconds of the stream. Let $a_c$ denote the incoming audio segment of the $c$-th generation chunk. At each chunk, only $a_c$ is encoded, and the backbone's bidirectional self-attention is replaced with causal attention masks. Write $e_c^{(0)}$ for the feature-extractor output of $a_c$ and $e_c^{(\ell)}$ for the hidden states after layer $\ell$. Layer $\ell$ forms its queries from $e_c^{(\ell-1)}$ but prepends its own cached tokens $C_{c-1}^{(\ell)}$ to the keys and values,
\begin{equation}
\label{eq:caq_attn}
e_c^{(\ell)} = \mathrm{Layer}^{(\ell)}\bigl(\underbrace{e_c^{(\ell-1)}}_{\text{queries}};\;\underbrace{C_{c-1}^{(\ell)} \oplus e_c^{(\ell-1)}}_{\text{keys, values}}\bigr),
\end{equation}
so the chunk attends causally to $S$ tokens of history at every depth of the network, not merely at the input. Each layer then updates its own queue with the tokens it just consumed, evicting the oldest:
\begin{equation}
\label{eq:caq_queue}
C_c^{(\ell)} = \bigl(C_{c-1}^{(\ell)} \oplus e_c^{(\ell-1)}\bigr)[-S{:}], \qquad \ell = 1,\dots,L,
\end{equation}
where $\oplus$ denotes temporal concatenation, $[-S{:}]$ keeps the most recent $S$ tokens, and every $C_0^{(\ell)}$ is initialized with silence features. Keeping the caches separate per layer is what makes the context deep rather than shallow: a token stored in $C^{(\ell)}$ was itself produced by attending to $C^{(\ell-1)}$ at its own time step, so the effective receptive field accumulates recursively across both time and depth. After encoding, the driving condition is constructed only from the last $N$ time-aligned tokens, which correspond to the current chunk. For each such token, we gather the hidden states of all $L$ layers and stack those of its $\pm r$ neighboring tokens,
\begin{equation}
\label{eq:caq_cond}
h = \mathrm{Stack}_{\pm r}\Bigl(\bigl\{e_c^{(\ell)}[-N{:}]\bigr\}_{\ell=1}^{L}\Bigr) \in \mathbb{R}^{N \times (2r+1) \times L \times D},
\end{equation}
where $D$ is the feature dimension.
Thus every chunk is encoded against a consistent, long-range acoustic context, removing the feature instability of isolated small-window encoding.

\subsection{Audio-Conditioned DiT Motion Head}
Let $h$ denote the audio condition produced by CAQ for the current chunk. The chunk of motion latents $M$ is treated as a 1-D sequence of $N$ motion tokens and processed through a stack of transformer blocks. Each block is equipped with four key mechanisms. Self-attention with RoPE~\cite{rope} captures temporal dependencies among motion tokens. Cross-attention over audio features injects phonetic and prosodic conditioning. Past-motion attention attends to previously generated motion tokens for temporal coherence. Finally, adaptive layer normalization with time embedding adapts layer statistics based on the diffusion timestep.

For training, we adopt a DDIM scheduler~\cite{ddim} with prediction type sample. Given a noised chunk $M_\tau$ at diffusion timestep $\tau$, the model predicts the clean chunk:
\begin{equation}
\label{eq:diff}
\mathcal{L}_{\mathrm{mot}} = \mathbb{E}_{\tau, \epsilon}\bigl[\lVert M - f_\theta(M_\tau, \tau, h) \rVert_2^2\bigr],
\end{equation}
where $f_\theta$ is the DiT denoiser.

\subsection{Contrastive Sync Loss}
To strengthen audio--visual lip correspondence, we introduce a window-level contrastive sync loss operating directly in the motion latent space. Let $l_t$ denote the lip configuration at frame $t$, taken as the subset of the $K$ implicit keypoints that covers the mouth region, and let $a_t$ denote the corresponding Wav2Vec2 audio feature. Both sequences are sliced into sliding windows of 16 frames with stride 8, and the resulting windows are flattened into the batch dimension. Two projectors, $\mathrm{Proj}_{\mathrm{lip}}$ and $\mathrm{Proj}_{\mathrm{audio}}$, each containing temporal aggregation over the window rather than a per-frame mapping, encode a lip window and its time-aligned audio window into a shared embedding space:
\begin{align}
q_i &= \mathrm{Proj}_{\mathrm{lip}}\bigl(l_i\bigr) \in \mathbb{R}^{d_{c}}, \\
k_i &= \mathrm{Proj}_{\mathrm{audio}}\bigl(a_i\bigr) \in \mathbb{R}^{d_{c}},
\end{align}
where $l_i$ and $a_i$ denote the $i$-th lip and audio windows and $d_{c}$ is the common embedding dimension.

\textbf{Sync-expert pretraining.} The two projectors are first pretrained on ground-truth audio--video pairs. Within a batch of $B$ window pairs $\{(q_i, k_i)\}_{i=1}^{B}$, the time-aligned pair is positive, while all other $k_j$ ($j \neq i$) serve as in-batch negatives, giving the InfoNCE objective:
\begin{equation}
\label{eq:sync}
\mathcal{L}_{\mathrm{sync}} = -\frac{1}{B}\sum_{i=1}^{B}
\log \frac{
    \exp\bigl(\mathrm{sim}(q_i, k_i) / \kappa\bigr)
}{
    \sum_{j=1}^{B} \exp\bigl(\mathrm{sim}(q_i, k_j) / \kappa\bigr)
},
\end{equation}
where $\kappa$ is the temperature. When training the motion generator, both projectors are frozen, and Eq.~\eqref{eq:sync} is applied, providing a stable synchronization signal throughout generator training.

\subsection{Adversarial Training and Overall Objective}
To further improve the temporal naturalness of the generated motion, a lightweight temporal discriminator $D_\psi$, built from temporal convolutions, operates directly in the motion latent space and distinguishes ground-truth motion-latent clips from generated ones. $D_\psi$ is trained with the standard hinge objective, and the DiT is trained to fool it via the non-saturating loss
\begin{equation}
\label{eq:adv}
\mathcal{L}_{\mathrm{adv}} = -\,\mathbb{E}_{\hat{M}\sim p_{\theta}}\bigl[D_\psi(\hat{M})\bigr],
\end{equation}
where $\hat{M}$ denotes motion-latent chunks generated by the DiT. This temporal critic penalizes jitter and implausible dynamics that per-frame losses cannot capture.

With paired $(I_0, A, \{I_t^{\mathrm{gt}}\})$, the DiT is trained by minimizing the composite loss:
\begin{equation}
\label{eq:total}
\mathcal{L}_{\mathrm{DiT}} = \lambda_{\mathrm{mot}}\mathcal{L}_{\mathrm{mot}}
+ \lambda_{\mathrm{feat}}\mathcal{L}_{\mathrm{feat}}
+ \lambda_{\mathrm{sync}}\mathcal{L}_{\mathrm{sync}}
+ \lambda_{\mathrm{adv}}\mathcal{L}_{\mathrm{adv}},
\end{equation}
where $\mathcal{L}_{\mathrm{mot}}$ is the diffusion denoising loss in latent space, $\mathcal{L}_{\mathrm{feat}}$ is an auxiliary feature-space loss on the decoded motion parameters (keypoints, pose, expression), $\mathcal{L}_{\mathrm{sync}}$ is the lip-sync contrastive loss defined in Eq.~\eqref{eq:sync}, and $\mathcal{L}_{\mathrm{adv}}$ is the adversarial loss in Eq.~\eqref{eq:adv}.

\begin{figure*}[htb]
\centering
\includegraphics[width=0.9\textwidth]{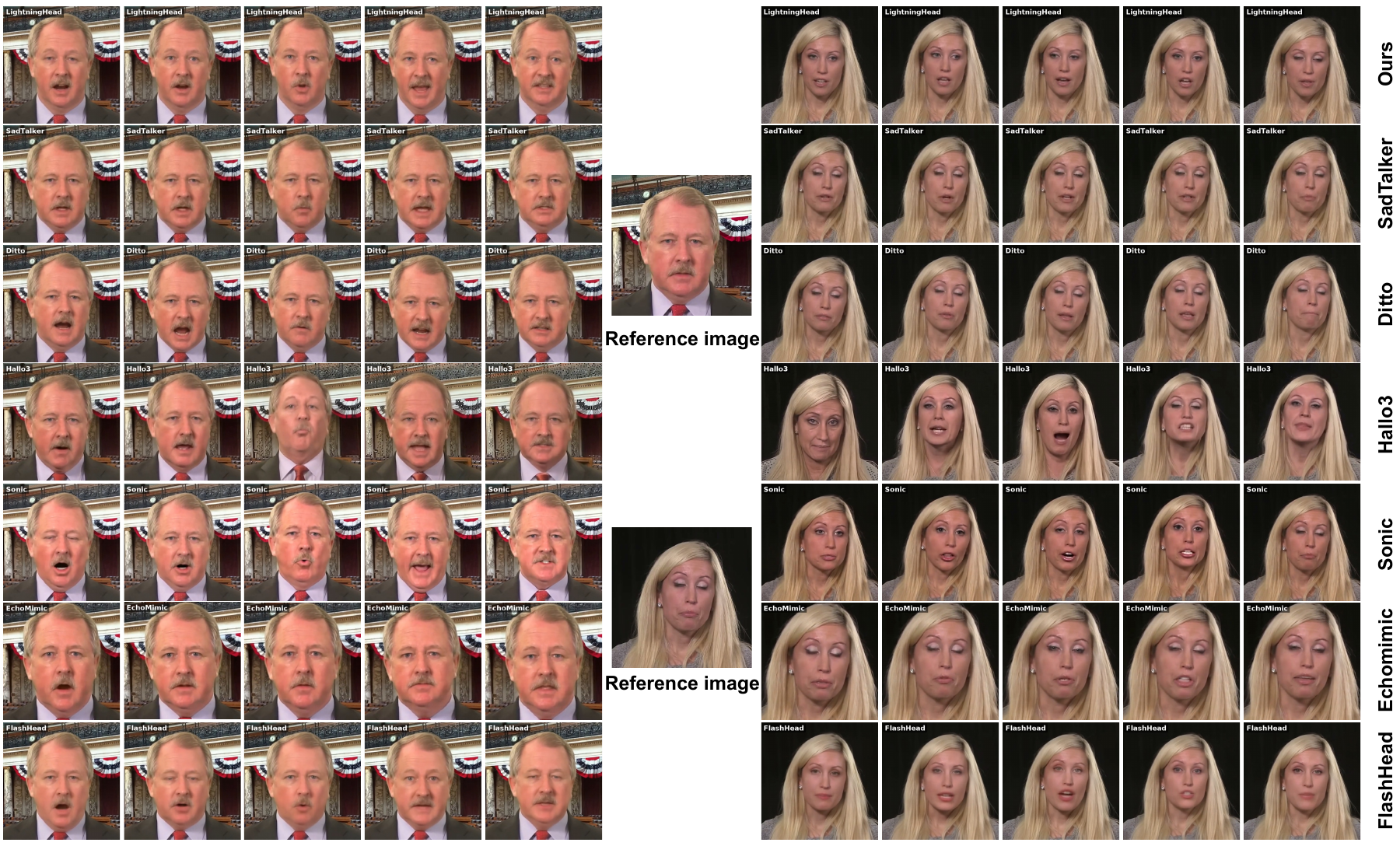}
\caption{Qualitative comparison on two reference identities. For each case, the reference image is shown in the middle, and every method generates frames driven by the same speech segment. LightningHead preserves identity and background details while producing natural, well-synchronized lip motion.}
\label{fig:qual}
\end{figure*}

\section{Experiments}
\subsection{Experimental Setup}

\textbf{Datasets.} We collect a large and diverse set of talking-face videos and apply multiple filters to ensure data quality and consistency, including face detection, scene cut detection, blurry detection, and speaker diarization. After filtering, we obtain 142 hours of high-quality training data. The retained videos are standardized to 25~FPS, cropped to $512 \times 512$ and encoded into motion templates using our KL-regularized motion encoder. For evaluation, we use the HDTF~\cite{zhang2021flow} dataset and our curated LightningBench. For HDTF, we randomly sample 100 videos with an average duration of 137.1 seconds. And LightningBench consists of 1,000 5-second video clips covering diverse languages and scenarios.

\textbf{Evaluation metrics.} We evaluate visual quality, lip synchronization, identity preservation, and inference efficiency by the Fr\'echet Inception Distance (FID)~\cite{fid}, Fr\'echet Video Distance (FVD)~\cite{fvd}, CSIM~\cite{arcface}, Sync-C, Sync-D~\cite{prajwal2020lip}, and frames per second (FPS). 

\textbf{Implementation details.} The warping model is trained on 8 NVIDIA H100 GPUs following the LivePortrait training protocol, with an additional KL regularization term weighted by $\lambda_{\mathrm{kl}}=10^{-4}$. Our DiT contains 8 transformer blocks with a hidden dimension of 512 and is trained for 300,000 steps on a single NVIDIA H100 GPU with a batch size of 32 and a learning rate of $10^{-4}$ using AdamW and EMA. The loss weights are $\lambda_{\mathrm{mot}}=1$, $\lambda_{\mathrm{feat}}=10$, $\lambda_{\mathrm{sync}}=0.1$, and $\lambda_{\mathrm{adv}}=0.1$. The motion chunk size is 32, with 2 denoising steps used during inference.

\textbf{Baselines.} We compare against six strong audio-driven baselines using their official checkpoints: SadTalker~\cite{zhang2023sadtalker}, Hallo3~\cite{hallo3}, EchoMimic~\cite{chen2025echomimic}, and Sonic~\cite{sonic}, which do not reach real-time throughput, as well as the real-time Ditto~\cite{li2025ditto} and FlashHead Lite~\cite{flashhead}.

\begin{table}[htb]
\centering
\small
\setlength{\tabcolsep}{2.5pt}
\begin{tabular}{l|c|c|c|c|c}
\hline
\textbf{Method} & \textbf{FID}$\downarrow$ & \textbf{FVD}$\downarrow$ & \textbf{Sync-C}$\uparrow$ & \textbf{Sync-D}$\downarrow$ & \textbf{FPS}$\uparrow$ \\
\hline
\multicolumn{6}{l}{\textit{Non-real-time methods}} \\
\hline
SadTalker~\shortcite{zhang2023sadtalker} & \underline{28.96} & \underline{101.68} & 6.862 & \underline{7.909} & \textbf{2.17}$^\dagger$ \\
Hallo3~\shortcite{hallo3} & 42.77 & 175.82 & \underline{7.168} & 8.898 & 0.16$^\dagger$ \\
EchoMimic~\shortcite{chen2025echomimic} & 42.41 & 168.06 & 6.036 & 9.186 & \underline{0.81}$^\dagger$ \\
Sonic~\shortcite{sonic} & \textbf{15.77} & \textbf{40.63} & \textbf{7.754} & \textbf{7.416} & 0.56 \\
\hline
\multicolumn{6}{l}{\textit{Real-time methods}} \\
\hline
Ditto~\shortcite{li2025ditto} & 23.44 & \underline{86.89} & 5.094 & 9.550 & 45.04$^\dagger$ \\
FlashHead~\shortcite{flashhead} & \textbf{20.08} & \textbf{84.57} & \underline{7.388} & \underline{8.004} & \underline{96}$^\dagger$ \\
Ours & \underline{22.56} & 89.55 & \textbf{7.699} & \textbf{7.754} & \textbf{124.7} \\
\hline
\end{tabular}
\caption{Quantitative comparison on HDTF. Methods are grouped by whether they reach real-time throughput. Quality metrics are measured by us using official checkpoints. FPS is measured on a single NVIDIA RTX 4090; values marked $^\dagger$ are quoted from \citet{flashhead}. Rankings are computed within each group: the best result is in \textbf{bold} and the second best is \underline{underlined}.}
\label{tab:hdtf}
\end{table}

\begin{table}[htbp]
\centering
\small
\setlength{\tabcolsep}{2pt}
\begin{tabular}{l|c|c|c|c|c}
\hline
\textbf{Method} & \textbf{FID}$\downarrow$ & \textbf{FVD}$\downarrow$ & \textbf{Sync-C}$\uparrow$ & \textbf{Sync-D}$\downarrow$ & \textbf{CSIM}$\uparrow$ \\
\hline
\multicolumn{6}{l}{\textit{Non-real-time methods}} \\
\hline
SadTalker~\shortcite{zhang2023sadtalker} & 31.46 & 135.98 & 6.173 & \underline{8.024} & \textbf{0.903} \\
Hallo3~\shortcite{hallo3} & \underline{21.96} & \underline{62.90} & \underline{6.337} & 9.001 & 0.772 \\
EchoMimic~\shortcite{chen2025echomimic} & 36.90 & 125.01 & 5.335 & 9.198 & 0.855 \\
Sonic~\shortcite{sonic} & \textbf{17.03} & \textbf{50.79} & \textbf{6.799} & \textbf{7.723} & \underline{0.859} \\
\hline
\multicolumn{6}{l}{\textit{Real-time methods}} \\
\hline
Ditto~\shortcite{li2025ditto} & \underline{22.83} & 104.49 & 4.644 & 9.552 & \textbf{0.912} \\
FlashHead~\shortcite{flashhead} & 22.88 & \underline{93.94} & \textbf{6.878} & \underline{7.838} & 0.819 \\
Ours & \textbf{21.06} & \textbf{69.87} & \underline{6.639} & \textbf{7.650} & \underline{0.896} \\
\hline
\end{tabular}
\caption{Quantitative comparison on LightningBench. Conventions follow Table~\ref{tab:hdtf}.}
\label{tab:lbench}
\end{table}

\begin{figure}[t]
\centering
\includegraphics[width=0.95\columnwidth]{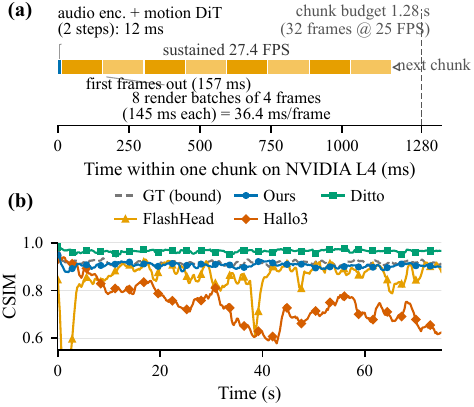}
\caption{(a) Profiling of one 32-frame generation chunk on an NVIDIA L4 (BF16, $512 \times 512$). (b) CSIM against the reference frame over a 75-s HDTF clip.}
\label{fig:deploy}
\end{figure}

\subsection{Quantitative Results}
Tables~\ref{tab:hdtf} and~\ref{tab:lbench} compare LightningHead with strong baselines on HDTF and LightningBench, with methods grouped into non-real-time and real-time categories.

Among real-time methods, LightningHead is the strongest overall. On HDTF, it delivers the best lip synchronization in the group with visual quality close to the group best; on the LightningBench, it leads the group in FID, FVD, and Sync-D and ranks second in Sync-C and CSIM. It is meanwhile the fastest method overall, reaching 124.7~FPS on an NVIDIA RTX 4090 and sustaining 27.4~FPS even on a low-power NVIDIA L4. Notably, LightningHead is also highly competitive against methods that are far from real time. On HDTF, it surpasses SadTalker, Hallo3, and EchoMimic, and on LightningBench it beats Sonic in both Sync-D and CSIM.

\textbf{Identity preservation over time.} Fig.~\ref{fig:deploy}(b) plots CSIM against the reference frame over a 75-s HDTF clip.  The baselines separate into three temporal behaviors: Ditto scores above the bound because its face tends toward stillness, so its high CSIM reflects suppressed motion rather than better preservation; FlashHead intermittently produces blurry frames, visible as the deep transient dips of its curve; and Hallo3 exhibits temporal error accumulation, steadily drifting away from the reference identity as generation proceeds. And LightningHead tracks this bound throughout, with a drift slope identical to that of the ground truth.

\textbf{Inference.} Fig.~\ref{fig:deploy}(a) shows the profiling on an NVIDIA L4. For each 32-frame chunk (1.28~s), the audio encoder and the motion DiT generate all motion latents in only 12~ms. And then warping renderer emits the frames in 8 batches of 4 at 36.4~ms per frame. Iterative denoising is negligible thanks to the compact motion latent space and light-weight DiT, and the first frames of a chunk are ready 157~ms after its audio arrives. Detailed profiling results are in the Appendix.

\begin{table}[t]
\centering
\small
\setlength{\tabcolsep}{2.5pt}
\begin{tabular}{l|c|c|c|c}
\hline
\textbf{Variant} & \textbf{FID}$\downarrow$ & \textbf{FVD}$\downarrow$ & \textbf{Sync-C}$\uparrow$ & \textbf{Sync-D}$\downarrow$ \\
\hline
w/o CAQ & 25.43 & 90.01 & \underline{7.236} & \underline{7.869} \\
w/o $\mathcal{L}_{\mathrm{sync}}$ & \underline{24.98} & \textbf{87.34} & 6.547 & 8.296 \\
w/ appearance latents & 26.01 & \underline{88.83} & 5.989 & 8.732 \\
\hline
Full model & \textbf{22.56} & 89.55 & \textbf{7.699} & \textbf{7.754} \\
\hline
\end{tabular}
\caption{Ablation study on HDTF. The best result per column is in \textbf{bold} and the second best is \underline{underlined}.}
\label{tab:ablation}
\end{table}

\subsection{Qualitative Results}
Fig.~\ref{fig:qual} presents qualitative comparisons against all baselines on two reference identities, where each method is driven by the same speech segment. LightningHead faithfully preserves identity and background while producing natural, well-articulated lip shapes, and three observations stand out. First, the reference image of the right case happens to be captured with closed eyes. LightningHead naturally reopens them during generation, whereas SadTalker, Ditto, and EchoMimic keep the eyes closed throughout. Second, most baselines inherit a gaze fixed at that of the reference image, while LightningHead produces natural gaze movement. Third, the pixel-level generative methods Hallo3 and FlashHead appear blurrier overall, and Hallo3 further suffers from severe error accumulation, drifting away from the reference identity as generation proceeds.

\begin{figure}[!ht]
\centering
\includegraphics[width=0.85\columnwidth]{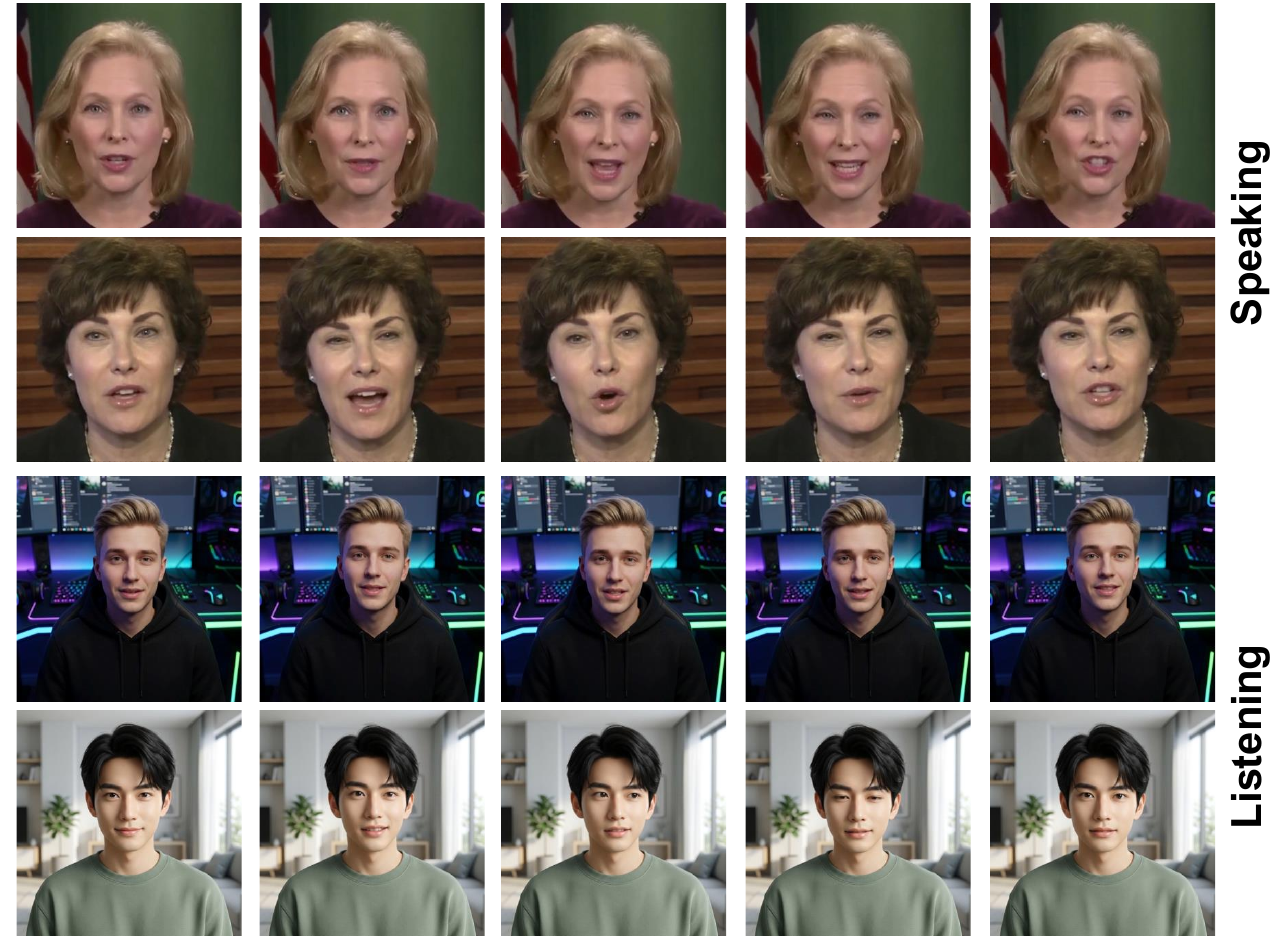}
\caption{Samples generated by LightningHead in the speaking mode (top two rows) and the listening mode (bottom two rows).}
\label{fig:samples}
\end{figure}

Fig.~\ref{fig:samples} further showcases samples generated in both modes. In the speaking mode, LightningHead produces expressive, well-articulated facial dynamics across diverse identities and backgrounds. In the listening mode, where the input audio contains no active speech, competing methods tend to collapse into a nearly static pose; in contrast, LightningHead, produces natural and responsive behaviors, including gaze shifts, eye blinks, subtle smiles, and nodding, which are essential for convincing full-duplex interaction.

\subsection{Ablation Studies}
We ablate the three key components of LightningHead in Table~\ref{tab:ablation}.

\textbf{w/o CAQ.} We replace Contextual Audio Queuing with isolated small-window encoding: each generation chunk is encoded by Wav2Vec2 using only its local audio segment, without the fixed-length context queue. Deprived of long-range acoustic context, the audio features fluctuate across chunk boundaries, which degrades lip synchronization and introduces visible temporal jitter in the generated motion.

\textbf{w/o $\mathcal{L}_{\mathrm{sync}}$.} We remove the latent contrastive sync loss and train the DiT with the remaining objectives only. Without explicit audio--visual alignment supervision in the motion latent space, lip synchronization degrades noticeably, confirming that the diffusion denoising loss alone provides insufficient sync supervision.

\begin{figure}[t]
\centering
\includegraphics[width=0.9\columnwidth]{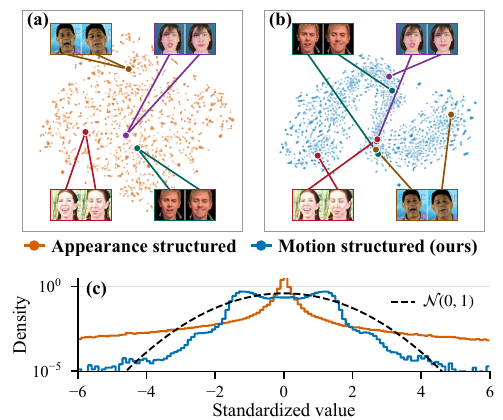}
\caption{Motion latent space visualization. t-SNE embeddings of (a) original LivePortrait features and (b) our KL-regularized motion-structured latents; (c) standardized feature distributions.}
\label{fig:latent}
\end{figure}

\textbf{w/ appearance latents.} We train the same DiT on the appearance-structured features extracted by the original LivePortrait motion extractor. As shown in Fig.~\ref{fig:latent}, the features are more strongly organized by identity, with frames from the same subject remaining close even under different motions. In contrast, our latents exhibit greater motion-level consistency across identities. Their t-SNE visualization also reveals a smooth, low-dimensional manifold in the two-dimensional embedding space, a structure following manifold assumption ~\cite{li2026back}. Fig.~\ref{fig:latent}(c) further explains the failure. The raw features form a sharp central spike by ~94\% low-variance dimensions. Under the shared diffusion noise scale, the spike dimensions are immediately noise-dominated. In contrast, our motion-structured latents provide a more balanced representation. Consistent with this, the model trained on motion-structured latents achieves better performance than the one trained on the original LivePortrait features. These results suggest that motion-structured latents are better aligned with our objective of predicting motion dynamics.

\section{Conclusion}
We presented LightningHead, a real-time one-shot portrait
animation framework coupling an audio-conditioned DiT with
motion--appearance warping. KL-regularized motion latents and
contextual audio queuing enable stable long-duration generation
at 27.4 FPS on consumer-grade GPUs. Future work will explore full-body animation and more efficient attention mechanisms.

\section{Ethical Statement}

This work is intended to support accessible communication,
virtual avatars, and human--computer interaction. However,
audio-driven portrait animation may also be misused for
impersonation, non-consensual content generation, and deceptive
media. Our method should be used only with appropriate consent
and with clear disclosure of synthesized content. We encourage
safeguards such as content provenance, watermarking, and
identity-use authorization in practical deployments. We also
recognize privacy and consent concerns associated with
talking-face data and generated identities. Users should respect
privacy, copyright, and applicable laws, and should not use this
technology to produce misleading or harmful content.

\section{Acknowledgments}
This work was partly supported by the Natural Science Foundation Program of Shandong Province (ZR2026ZD05), the Taishan Scholars Foundation of Shandong Province (tsqn202507225) and the Natural Science Foundation of Chongqing (CSTB2025NSCQ-GPX0857).

\bibliography{aaai2027}

\end{document}